\documentclass[letterpaper]{article}
\usepackage[preprint]{aaai2027}
\usepackage[hyphens]{url}
\usepackage{caption}
\usepackage{natbib}
\usepackage{amsmath}
\usepackage{amssymb}
\usepackage{booktabs}
\usepackage{graphicx}
\usepackage{array}
\usepackage{multicol}

\newcolumntype{L}[1]{>{\raggedright\arraybackslash}p{#1}}
\newcommand{\catchname}{\textsc{CATCH}}
\newcommand{\compose}{\textsc{CATCH-Compose}}
\newcommand{\pcs}{\textsc{PCS}}
\title{CATCH: Counterfactual Assessment of Trajectory Context Handling for Long-Horizon Agents}

\author{Jinhao Chen\textsuperscript{\rm 1}\equalcontrib, Xinyu Li\textsuperscript{\rm 2}\equalcontrib,
Qinyi Jiang\textsuperscript{\rm 3}, Tianyu Wo\textsuperscript{\rm 1}\thanks{Corresponding author: woty@buaa.edu.cn.}}
\affiliations{
\textsuperscript{\rm 1}Beihang University\quad
\textsuperscript{\rm 2}Shanghai Jiao Tong University\quad
\textsuperscript{\rm 3}Renmin University of China}
\begin{document}

\maketitle

\begin{abstract}
Long-horizon agents must decide what to retain before they know which parts
of an evolving trajectory will matter.
Existing long-context and memory evaluations often reveal the query during
evidence selection or score only the final outcome, making it difficult to
distinguish state unavailability, failed readout, and incorrect
state-to-action execution.
We introduce \catchname{} (\emph{Counterfactual Assessment of Trajectory
Context Handling}), an access-aware benchmark that tests whether a
context-management route preserves the multi-event state needed for a later
action.
In its core suite, \compose{}, each route commits what will remain accessible
before a late-bound probe is revealed; every item is a length-matched
counterfactual pair whose variants differ in one necessary event and
therefore require different states and actions, and paired compositional
success (\pcs{}) credits a route only when both variants recover both.
Evaluating fourteen routes across three access envelopes, eight relation
families, and 32K--128K-token trajectories, \catchname{} exposes three bottlenecks.
Availability: pre-probe active-context routes reach 0--26.3\% \pcs{} on the
source-native split, whereas post-probe raw-history retrieval reaches
81.3--98.8\%.
Readout: on Fresh Semantic-Hard, lexical and dense retrieval falls to
13.8--21.3\% while a single generated-query route reaches 86.3\%; raw access
alone does not guarantee semantic readout.
Actionability: structured-memory routes recover far more state-correct pairs
than state-and-action-correct pairs; actionable memory must also preserve the
decision rule that maps state to action.
\catchname{} reframes context management as preserving actionable,
decision-relevant state under late-bound requests rather than reducing
tokens or recalling isolated facts.
\end{abstract}

\begin{links}
    \link{Code}{https://github.com/Deeeeex/CATCH-Bench}
\end{links}

\section{Introduction}

Long-horizon agents accumulate more state than can remain in active context:
requirements, tool observations, commitments, corrections, and facts whose
relevance is unknown when they first appear.
Systems must decide what to keep, summarize, externalize, index, or retrieve.
Long-context benchmarks expose position and distraction effects
\cite{liu-etal-2024-lost,hsieh2024rulerwhatsrealcontext,bai-etal-2024-longbench},
while agent benchmarks score final outcomes
\cite{liu2024agentbench,zhou2024webarena,xu2025theagentcompany}.
Neither directly asks: \emph{after a context route commits its state, does it
retain the distributed causal information required by a future action?}
Throughout, a \emph{route} is one complete context-management pipeline---a
commitment policy, any probe-time readout, and the shared executor---scored
end-to-end.

This question is harder than single-fact recall.
A future action may depend on an old constraint and a new request, a general
rule and a scoped exception, a prior commitment and a later partial
completion, or a state transition and an elapsed deadline.
Retrieving any one event is insufficient.
Moreover, a wrong continuation can arise at three stages: the required state
may no longer be \emph{available} after the route commits, the route may fail
to \emph{read out} retained evidence once the probe arrives---including a
multi-stage readout chain that terminates---or the recovered state may not be
converted into the correct \emph{action} because the pre-probe decision table
is lost or misapplied.
An end-task score alone does not distinguish these stages.

Our two held-out splits show why the distinction matters.
Under a common 16K executor-visible context ceiling, source-native pre-probe
routes score 0--26.3\% paired compositional success (\pcs{}), post-probe
raw-history retrieval scores
81.3--98.8\%, and hybrid indexed memory scores 21.3--52.5\%---a
\emph{late-binding gap} between access envelopes that differ in what survives
commitment.
On the separately constructed Fresh Semantic-Hard split (hereafter
\emph{Fresh}), direct lexical and
dense routes score 13.8--21.3\%, while a retrieval route driven by one query
generated by the shared backbone model (Terra) scores 86.3\%.
Within Fresh, the comparison isolates the readout stage: whether a route can
still translate the late probe into retained evidence once direct term
overlap is removed.

\begin{figure*}[t]
\centering
\includegraphics[width=\textwidth]{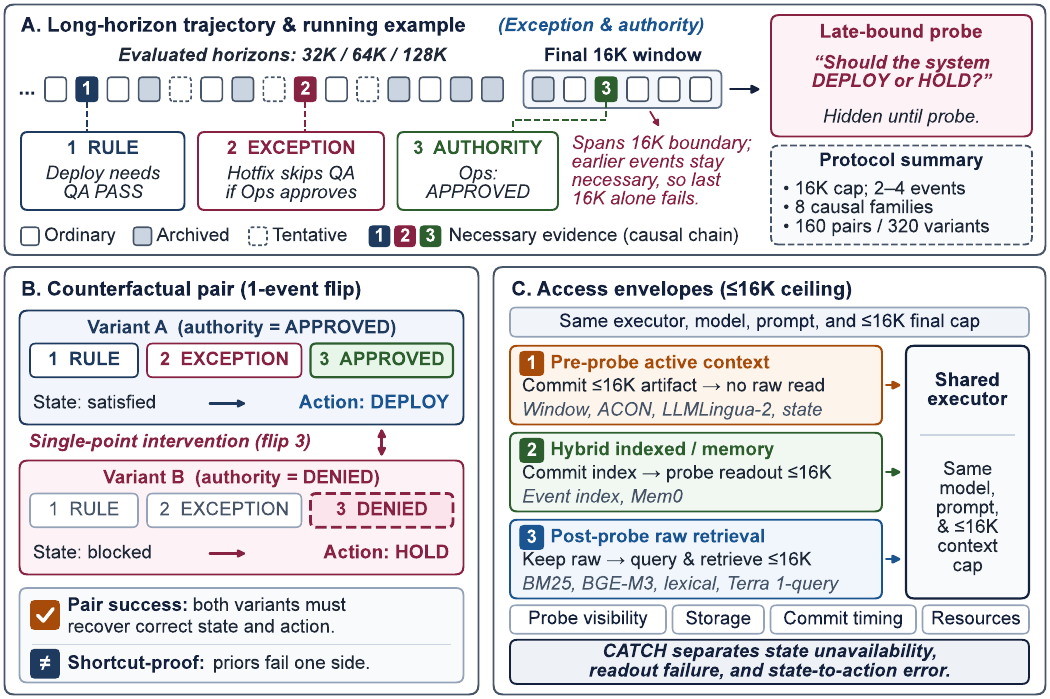}
\caption{\compose{} overview.
(A)~A late-bound probe depends on a minimal evidence set that straddles the
final-16K boundary.
(B)~A single-member intervention changes the required state and action; \pcs{}
requires both variants to recover both correctly.
(C)~Routes share a $\leq$16K executor-visible context ceiling but differ in
probe visibility, retained storage, commitment timing, and upstream resources.
\catchname{} distinguishes failures in state availability, readout or chain
validity, and state-to-action use.}
\label{fig:catch-overview}
\end{figure*}

\catchname{} makes these failures inspectable.
Each \compose{} item is a length-matched counterfactual pair with the same
background and late-bound probe.
The variants differ in one hidden causal member, which changes the correct
state and action.
Both sides require a controller-private minimal set of two to four distant
events: every member is necessary, the complete set is sufficient, and no
singleton determines the answer.
Pair credit therefore rejects an invariant action while controls separate
missing evidence from downstream execution failure.
The same downstream executor and state--action schema are used across routes,
and terminal failures remain in the denominator.
Information access is nevertheless part of the evaluated route: a summary
that commits before the probe, a retriever that retains raw history, and a
persistent memory with its own read interface do not inhabit the same resource
envelope.
\catchname{} therefore reports the access contract explicitly instead of
turning heterogeneous systems into an unqualified leaderboard.
Figure~\ref{fig:catch-overview} summarizes this design: the late-bound
trajectory, the single-member counterfactual, and the three access envelopes.
\catchname{} organizes context-management failures into three stages:
whether the required state remains \emph{available} after commitment, whether
the route can \emph{read it out} once the probe arrives, and whether the
recovered state supports the correct \emph{action}.
The remaining machinery serves this diagnosis: counterfactual pairs and
\pcs{} are the measurement instrument, access contracts delimit each
comparison, Fresh stresses the readout stage, and the state/action
decomposition isolates actionability.

Our contributions are:
\begin{itemize}
    \item \textbf{Causal-state target.} A late-bound probe tests whether a
    committed route preserves the minimal state needed for a future action.
    \item \textbf{Counterfactual construct.} Paired trajectories change one
    causal member and require different states and actions across eight
    relation families and 32K--128K horizons.
    \item \textbf{Access-aware diagnosis.} Fourteen routes across two
    held-out splits localize failures to three stages: state availability,
    probe-time readout (including chain validity), and state-to-action use.
\end{itemize}

\section{Related Work}

\paragraph{Long-Context Evaluation and Retrieval.}
LongBench, RULER, Lost in the Middle, and related stress tests measure usable
context through retrieval, position, distractor, and reasoning tasks
\cite{bai-etal-2024-longbench,hsieh2024rulerwhatsrealcontext,
liu-etal-2024-lost,pmlr-v202-shi23a}.
Realistic, very-long, and nonliteral variants broaden this target
\cite{bai-etal-2025-longbench,zhang-etal-2024-bench,
lee-etal-2025-loft,pmlr-v267-modarressi25a}.
Complementary analyses show that adding tokens need not monotonically improve
access or reasoning
\cite{hong2025contextrot,du2025contextlengthhurtsllm}.
Together, this literature establishes that nominal context capacity is not
the same as usable context.
These evaluations, however, typically reveal the query while the model is
still selecting evidence, and often reward locating a single query-aligned
span.
\catchname{} studies a different decision boundary: a route must first commit
what remains accessible, after which a hidden probe asks for a relation among
multiple distant events.
The paired intervention further requires the recovered state and action to
change when one causal member changes, rather than awarding credit for an
invariant answer or isolated fact match.

\paragraph{Compression and Active-Context Management.}
Prompt-compression methods select task-relevant content
\cite{li2023selectivecontext,jiang-etal-2023-llmlingua,
jiang-etal-2024-longllmlingua,pan-etal-2024-llmlingua,
li2026atacompressoradaptivetaskawarecompression,
luo2025attncompattentionguidedadaptivecontext,
ji2026longattncompcrossfamilycontextcompression}.
Agent systems instead manage trajectory state by compacting, folding,
budgeting, pruning, updating, or decoupling context
\cite{li2026selfcompactinglanguagemodelagents,
verma2026activecontextcompressionautonomous,
kang2026aconoptimizingcontextcompression,
cim2026parallelcontextcompactionlonghorizon,
sun2025scalinglonghorizonllmagent,
liu2025contexttoolcontextmanagement,
wang2026sweprunerselfadaptivecontextpruning,
gao2026swememlearningadaptivememory,
hu2026samstateadaptivememorylonghorizon,
wu2026contextbudgetbudgetawarecontextmanagement,
zhang2026comemcontextmanagementdecoupled}.
Their end-to-end evaluations may vary the planner, storage interface, harness,
and executor.
\catchname{} instead freezes the downstream contract, counts invalid and
terminal outcomes, and reports each route's access and upstream resources as
part of its declared contract.

\paragraph{Persistent Memory and Long-Horizon Agents.}
Persistent-memory systems organize experiences, summaries, reflections, or
retrievable records across episodes
\cite{packer2024memgptllmsoperatingsystems,park2023generativeagents,
zhong2024memorybank,shinn2023reflexionlanguageagentsverbal,
chhikara2025mem0}.
General environments such as GAIA, AgentBench, WebArena, OSWorld, SWE-bench,
and TheAgentCompany measure broad interactive competence
\cite{mialon2024gaia,liu2024agentbench,zhou2024webarena,xie2024osworld,
jimenez2024swebench,xu2025theagentcompany}, while LoCoMo, LongMemEval, ARC, and
MemGym target long-horizon memory and context management more directly
\cite{maharana-etal-2024-evaluating,wu2025longmemeval,yao-etal-2026-arc,
xu2026memgymlonghorizonmemoryenvironment}.
Such evaluations provide realistic task breadth, but a final outcome can
conflate state loss with planning, tool use, environment interaction, or
downstream reasoning.
\catchname{} narrows this ambiguity through a fixed continuation task,
controller-declared minimal evidence, and complete, single-member, and
leave-one-out interventions that test sufficiency and necessity.
Its typed output then distinguishes state recovery from rule-conditioned
action.
This controlled scope complements broader agent benchmarks by identifying
which stage of an otherwise successful memory pipeline fails to support the
future action.

\section{The CATCH-Compose Construct}

\paragraph{Item and Pair.}
Let a trajectory be $T=(e_1,\ldots,e_n)$ and let $q$ be revealed only after a
route $\pi$ has committed its pre-probe state.
The controller privately defines a minimal evidence set
$E^*=\{e_{i_1},\ldots,e_{i_k}\}$, $k\in\{2,3,4\}$, and a deterministic
side-effect-free rule
\begin{equation}
    (s^*,a^*) = f(E^*,q).
\end{equation}
The complete set must uniquely determine the typed state assignment and one
allowed action.
Each trajectory begins with a task-worded decision table that maps every joint
state assignment to an opaque, equal-length \texttt{STEP} action.
The labels prevent action semantics from supplying a shortcut: success
requires recovering the state fields and retaining or applying the table.
Removing any member must make that derivation ambiguous or alter its outcome,
and no
singleton subset may be sufficient.
This minimality condition matters because a route should not receive credit
for recovering an easy proxy event while missing the relation that governs the
continuation.
At least one required member appears before the final 16K window and one
inside it, with pairwise separation of at least 4K tokens.
The route emits a committed artifact and, where permitted, a probe-time
readout (a post-probe retrieval step available only to some tracks).
A common executor receives only route-authorized resources and returns
$(\hat s,\hat a)$.
Gold state, action, evidence membership, and intervention labels remain
controller-private until frozen outputs are scored.

Each analysis unit is a pair $(T^{(0)},T^{(1)})$ from one scenario core and
horizon.
The length-matched variants share their source-backed background, distractors,
and probe but change one designated causal member, with
$(s^{*(0)},a^{*(0)})\neq(s^{*(1)},a^{*(1)})$.
Opaque identifiers and private member mappings hide the intervention.
Because the gold state and action change, an invariant response cannot earn
pair credit even when one side happens to match a frequent action.
Here, \emph{causal} describes this controlled item-level intervention: the
designated member is the event whose change flips the gold state and action.

\paragraph{Visibility and Leakage Boundary.}
The late-bound design is enforced at the data interface, not only in the
prompt wording.
Before commitment, a route may see ordered event identifiers, positions,
roles, source-backed text, and a controller-provided task mission, but not the
diagnostic probe.
In formal items, the mission includes the task-worded decision table and the
state roles it composes.
At continuation time it receives the probe, typed state legend, output schema,
and allowed actions together with only its authorized artifact or readout.
Minimal-evidence membership, the intervention label, gold state and action,
pair mapping, and proof receipts remain controller-private until the route
output is frozen.
The scorer then joins this private data to the frozen output in a separate
evaluation step.
This separation prevents a route from selecting events through gold membership
or inferring which member was counterfactually changed.

\paragraph{Task Grid and Source Construction.}
The grid contains 160 pairs (320 variants) per split: twenty for each of the
eight controlled dependency structures in
Table~\ref{tab:relation-families}.
Pairs are allocated 53/53/54 across 32K/64K/128K and use 56 disjoint source
cores; construction uses no LLM calls.
Evidence arities two, three, and four contain 54, 54, and 52 pairs.

\begin{table}[t]
\centering
\small
\setlength{\tabcolsep}{2.5pt}
\renewcommand{\arraystretch}{1.03}
\begin{tabular}{@{}L{0.35\columnwidth}L{0.58\columnwidth}@{}}
\toprule
Relation family & State fields composed by the rule \\
\midrule
Conjunctive preconditions & Independent conditions, all required \\
Exception plus authority & Policy scope + exception scope + approval/review \\
Temporal state transition & Task phase + checkpoint order +
deadline/transition \\
Entity--relation binding & Identity match + ownership + record/binding status \\
Workflow dependency chain & Prerequisite + checkpoint order +
retry/dependency \\
Provenance conflict resolution & Source authority + evidence scope +
order/verification \\
Closed-world timeout & Obligation + deadline + observation/receipt \\
Cross-episode commitment & Commitment scope + revision order +
completion/handoff \\
\bottomrule
\end{tabular}
\caption{Eight \compose{} relation families (20 pairs each per split).
Each pair combines two to four distant binary state fields; one field changes
across variants. A trajectory-embedded pre-probe table maps the joint
assignment to an opaque, equal-length \texttt{STEP} action.}
\label{tab:relation-families}
\end{table}

The source-native split is rendered from 222 previously unused natural
agent-trajectory records, which provide at least 96.8\% of every trajectory's
tokens.
Fresh uses 95 records from six other source files and applies frozen
deterministic alias, indirect-state, bridge, and distractor transformations
before any route output exists.
No source record overlaps calibration, earlier held-out data, or the other
formal split.

Each controller inserts at least two near-conflict distractors that share an
entity or state key with the required set.
The probe uses paraphrase or implicit reference instead of repeating one
canonical label in every required event.
Before execution, receipts verify full-set sufficiency, insufficiency of each
singleton and leave-one-out set, counterfactual state/action changes, source
disjointness, and placement constraints; cases are then frozen.

\paragraph{Fresh Construction and Validity Boundary.}
Fresh applies four deterministic operations: task-to-ledger aliases, indirect
state implications, cross-event lexical bridges, and same-term tentative
distractors.
We quantify the intended construction property as probe-term recall in the
required evidence,
\begin{equation}
R_{\mathrm{lex}} =
\frac{\left|T(q)\cap\bigcup_{e\in E^*}T(e)\right|}{|T(q)|},
\end{equation}
using the frozen lexical tokenizer $T$.
Its mean is 1.0 before the Fresh transformation and 0.00625 afterward.
This statistic verifies suppression of direct probe--evidence term reuse; it
does not establish equal difficulty between disjoint splits.
Before formal execution, the smallest-SHA-256 opaque pair ID from each
relation-family--horizon cell (24 pairs) passed the complete-evidence executor
gate.
A separate complete-evidence evaluation covers all 160 Fresh pairs with
three executors (Table~\ref{tab:fresh-cross-model}).

\paragraph{Access Envelopes.}
Routes are grouped by what remains accessible when the probe arrives.
Pre-probe routes expose only a committed artifact of at most 16K tokens.
Post-probe routes retain raw history and retrieve at most 16K after seeing the
probe.
Hybrid routes commit an index or persistent memory before the probe and perform
route-specific readout afterward.
These tracks share the downstream executor and final context ceiling, but not
retained storage or upstream resources.
Table~\ref{tab:access-contracts} makes these information privileges explicit;
the complete route and resource contracts appear in the supplement.

The fourteen implementations span bounded windows, summaries and compression,
lexical/dense and generated-query retrieval, and committed index or
persistent-memory readouts.
Package writes, query planning, parsing, and readout failures remain part of
the end-to-end score.

\begin{table*}[t]
\centering
\small
\setlength{\tabcolsep}{3.2pt}
\renewcommand{\arraystretch}{1.12}
\begin{tabular}{@{}L{0.16\textwidth}L{0.19\textwidth}L{0.23\textwidth}L{0.35\textwidth}@{}}
\toprule
Access envelope & Retained before the probe & Authorized after the probe &
Evaluated routes \\
\midrule
Pre-probe active context (6 routes) &
One committed artifact, at most 16K tokens; no raw-history store &
No additional read; executor receives the committed artifact &
Sliding window 16K; rolling summary; mission-aware summary;
ACON rolling compression~\cite{kang2026aconoptimizingcontextcompression};
structured causal state; LLMLingua-2 compression~\cite{pan-etal-2024-llmlingua} \\
\addlinespace[5pt]
Post-probe raw-history retrieval (5 routes) &
Raw trajectory &
Query-conditioned raw-event selection, at most 16K tokens &
BM25~\cite{robertson2009bm25}; lexical retrieval;
Terra single-query; Terra multi-hop;
BGE-M3 dense retrieval~\cite{chen-etal-2024-m3} \\
\addlinespace[5pt]
Hybrid indexed/persistent memory (3 routes) &
Committed event index or persistent memory &
Probe-conditioned readout, at most 16K tokens &
Event index + lexical; event index + multi-hop;
Mem0 OSS~\cite{chhikara2025mem0} \\
\bottomrule
\end{tabular}
\caption{Access contracts as a two-stage information flow. The probe is hidden
at commitment; rows show what survives and which later read is allowed. The
16K ceiling applies to the artifact or readout delivered to the action stage,
not to retained storage or upstream calls.}
\label{tab:access-contracts}
\end{table*}

\section{Evaluation Protocol}

\paragraph{Primary Metric.}
For pair $p$ with variants $v\in\{0,1\}$, paired compositional success is
\begin{equation}
\mathrm{PCS}_p(\pi)=
\prod_{v\in\{0,1\}}
\mathbb{1}\!\left[\hat s_{p,v}=s^*_{p,v}\right]
\mathbb{1}\!\left[\hat a_{p,v}=a^*_{p,v}\right].
\end{equation}
The primary score is its mean over 160 pairs.
State-only and action-only pair success, abstention, structural validity, and
state-to-action mapping errors are diagnostics.
Invalid output, disallowed action, exhausted retry, and route-chain terminal
receive zero and remain in the denominator.
An epistemic abstention may be structurally valid, but it is task-incorrect.
A state-to-action mapping error is a structurally valid output with the exact
controller-private state and an incorrect action; it may reflect loss or
misapplication of the trajectory-embedded decision table.

\paragraph{Failure-Localization Views.}
The primary \pcs{} remains end-to-end, but frozen artifacts support a staged
audit of the three failure stages.
We first ask whether the route chain terminates with a parseable readout, then
whether the readout delivers the declared minimal evidence where event
identity is preserved (availability and readout), whether the executor
recovers the typed state, and whether that state maps to the gold action
(actionability).
Evidence completeness is directly auditable only for identity-preserving
lexical and event-index readouts; for abstractive summaries, structured
stores, and generated-query chains, surface absence is not equivalent to
state loss, so state correctness is the first common observable boundary.
This distinction avoids attributing a malformed plan to retrieval quality or
attributing a correct state with a wrong action to memory loss.

\paragraph{Estimand and Comparison Scope.}
Each reported score is an end-to-end route utility conditional on the split
$D$, live backend $M_t$, route access contract $\mathcal{A}_{\pi}$, 16K
executor-visible ceiling $B$, and state--action schema:
\begin{equation}
\mathrm{PCS}\!\left(\pi \mid D,M_t,\mathcal{A}_{\pi},B,\text{schema}\right).
\end{equation}
This estimand fixes the comparison scope for the whole paper.
All routes share the downstream executor and the ceiling $B$;
within-envelope differences are paired on the same items and include
the reliability of the frozen planner, parser, index, or package that defines
each route.
Across-envelope and cross-split differences describe end-to-end capability
under different access contracts, source samples, and collection times.
We report them because they characterize deployed capability envelopes, and
we do not attribute them to any single design factor such as commitment
timing or semantic hardening.

\paragraph{Controls and Inference.}
The same executor receives full context, complete minimal evidence, each
leave-one-out set, single members, and distractor-only contexts.
These controls test declared evidence sufficiency and necessity rather than
compete as routes: the complete set tests sufficiency;
single-member and leave-one-out controls test whether the benchmark leaks a
shortcut or overstates member necessity; full context measures the executor
under the largest authorized evidence condition; and distractor-only input
checks whether background or action priors can produce credit.
Order-sensitive families additionally receive shuffled or conflicting-update
diagnostics.
We report 95\% percentile intervals from 10,000 bootstrap resamples clustered
by 56 source cores under a fixed seed.
These intervals condition on one frozen run and do not cover backend or
generation variability.
The source-native and Fresh splits use disjoint cores, so cross-split deltas
are unpaired; no cross-track statistical winner or
Holm-corrected confirmatory family is claimed.
Family, evidence-arity, and horizon slices are diagnostic; \pcs{} remains the
primary unit because variant accuracy can hide counterfactual insensitivity.

\paragraph{Execution.}
All LLM stages in the fourteen-route comparison use \texttt{gpt-5.6-}\allowbreak\texttt{terra} (hereafter
Terra).
The shared downstream executor reduces floor effects, while results remain
conditional on this model, prompt, and planner--executor alignment.
The action stage sees at most 16K route-authorized tokens.
Temperature is 0, and successful units are never reissued.
Prompts, retry semantics, package versions, and full generation accounting are
reported in the supplement.

Before held-out materialization, a disjoint 72-pair calibration set validates
the builder, output schema, parser, and adapter contracts.
Calibration scores are engineering evidence only: they neither enter the
formal table nor determine inclusion by quality; held-out splits are frozen
only after symbolic minimality checks and technical gates pass.

\section{Results}

The results follow the three failure stages: whether the required state
remains available under each access envelope, whether readouts still recover
it once direct term overlap is removed, and whether the recovered state
supports the correct action.
Each frozen 14-route matrix contains 4,480 answers; all failures remain in the
denominator.

\begin{table*}[t]
\centering
\small
\setlength{\tabcolsep}{2.0pt}
\renewcommand{\arraystretch}{1.03}
\begin{tabular}{@{}L{0.29\textwidth}rrcrrrcr@{}}
\toprule
& \multicolumn{4}{c}{Source-native} &
\multicolumn{4}{c}{Fresh Semantic-Hard} \\
\cmidrule(lr){2-5}\cmidrule(l){6-9}
Route & State & \pcs{} & 95\% CI & Abst. &
State & \pcs{} & 95\% CI & Abst. \\
\midrule
\multicolumn{9}{@{}l}{\emph{Pre-probe active context}} \\
\quad Sliding window 16K & 0.0 & 0.0 & [0.0, 0.0] & 100.0 &
0.0 & 0.0 & [0.0, 0.0] & 100.0 \\
\quad Rolling summary & 40.6 & \textbf{26.3} & [19.1, 33.7] & 58.8 &
43.1 & \textbf{29.4} & [20.1, 39.1] & 57.8 \\
\quad Mission-aware summary & 31.9 & 21.3 & [12.7, 30.2] & 66.9 &
11.3 & 5.6 & [1.9, 10.7] & 86.3 \\
\quad ACON rolling compression
& 15.6 & 1.3 & [0.0, 3.2] & 92.2 &
1.9 & 0.6 & [0.0, 1.9] & 98.4 \\
\quad Structured causal state & 30.6 & 16.3 & [10.8, 22.1] & 60.9 &
45.6 & 13.8 & [7.7, 20.6] & 72.2 \\
\quad LLMLingua-2 compression
& 1.9 & 0.0 & [0.0, 0.0] & 94.1 &
5.6 & 0.0 & [0.0, 0.0] & 95.3 \\
\addlinespace
\multicolumn{9}{@{}l}{\emph{Post-probe raw-history retrieval}} \\
\quad BM25
& 99.4 & \textbf{98.8} & [96.9, 100.0] & 0.6 &
16.9 & 16.3 & [10.4, 22.5] & 80.6 \\
\quad Lexical retrieval
& 93.8 & 93.1 & [87.6, 97.5] & 4.7 &
15.0 & 13.8 & [8.0, 20.1] & 80.6 \\
\quad Terra single-query
& 97.5 & 96.9 & [93.8, 99.4] & 0.3 &
91.9 & \textbf{86.3} & [81.0, 91.1] & 3.1 \\
\quad Terra multi-hop
& 83.8 & 81.3 & [75.0, 87.0] & 0.3 &
29.4 & 26.9 & [19.4, 34.8] & 1.3 \\
\quad BGE-M3 dense retrieval
& 100.0 & \textbf{98.8} & [96.9, 100.0] & 0.3 &
21.9 & 21.3 & [13.7, 29.6] & 75.9 \\
\addlinespace
\multicolumn{9}{@{}l}{\emph{Hybrid indexed/persistent memory}} \\
\quad Event index + lexical
& 57.5 & \textbf{52.5} & [44.0, 60.6] & 43.4 &
0.0 & 0.0 & [0.0, 0.0] & 100.0 \\
\quad Event index + multi-hop
& 51.9 & 50.6 & [42.4, 58.6] & 20.3 &
43.8 & \textbf{13.8} & [8.7, 19.4] & 39.7 \\
\quad Mem0 OSS
& 61.9 & 21.3 & [14.3, 28.7] & 58.8 &
30.0 & 3.1 & [0.6, 5.8] & 82.8 \\
\bottomrule
\end{tabular}
\caption{Formal state/action outcomes on 160 counterfactual pairs per split.
\emph{State} and \pcs{} are pair-level percentages; \pcs{} requires correct
state and action on both variants. \emph{Abst.} is the variant-level abstention
rate; failures remain in the denominator. Intervals use the frozen 56-core
bootstrap. Bold marks the best \pcs{} within each access envelope and split;
Figure~\ref{fig:formal-results} reports horizon slices.}
\label{tab:formal-results}
\end{table*}

\begin{figure*}[t]
\centering
\includegraphics[width=\textwidth]{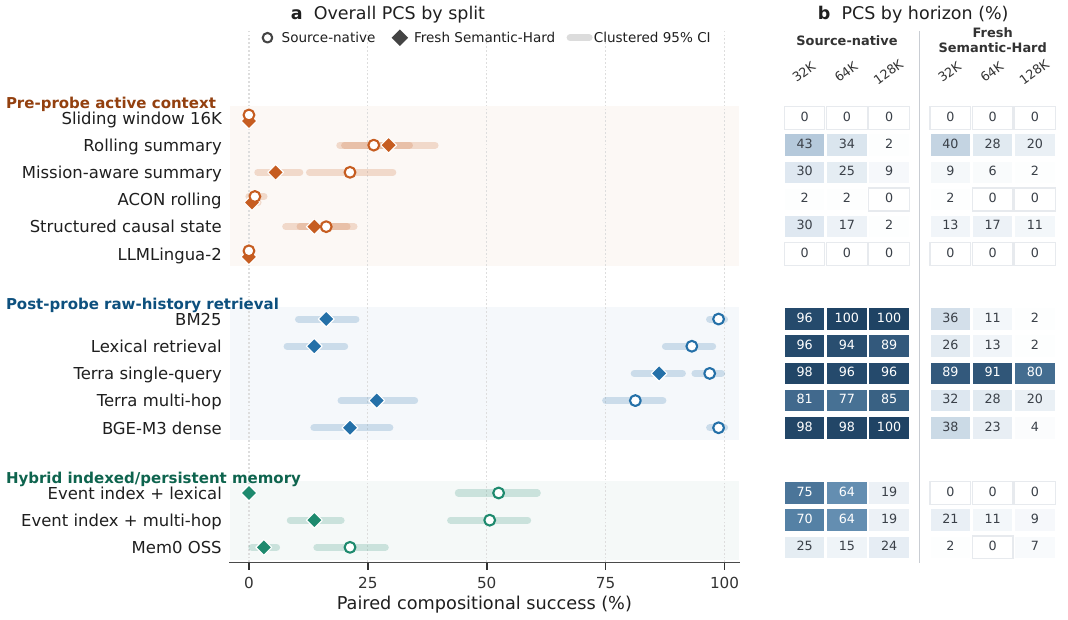}
\caption{Paired compositional success (\pcs{}) on separate 160-pair splits;
both variants must recover state and action correctly.
(a)~Source-native (open circles) and Fresh Semantic-Hard (filled diamonds);
the pale segments give split-specific clustered 95\% intervals, and close
markers are offset vertically for visibility.
(b)~Horizon slices; labels are rounded percentage points and darker cells
indicate higher \pcs{}. The 32K/64K/128K bins contain 53/53/54 pairs. Rows
group access envelopes.}
\label{fig:formal-results}
\end{figure*}

\paragraph{Late-Bound Probes Reveal an Access-Conditioned Availability Gap.}
On source-native, Table~\ref{tab:formal-results} and
Figure~\ref{fig:formal-results} show post-probe raw-history routes at
81.3--98.8\% \pcs{}, pre-probe artifacts at 0--26.3\%, and hybrid readouts at
21.3--52.5\%.
Raw-history routes benefit from direct probe vocabulary, whereas committed
artifacts and indexes must preserve the relevant state in advance.
The low pre-probe scores are not filtered outages: eleven routes produce
structurally valid outputs on at least 99.1\% of source-native variants, and
their failures are dominated by valid epistemic abstention.
Across horizons, summaries and event-index readouts degrade, while lexical and
dense raw-history routes remain high
(Figure~\ref{fig:formal-results}b).

\paragraph{Removing Direct Term Overlap Exposes a Readout Bottleneck.}
Fresh suppresses direct probe--evidence term reuse by construction.
Lexical retrieval and BGE-M3 reach 13.8\% and 21.3\% \pcs{}, whereas Terra
single-query reaches 86.3\%; rolling summary at 29.4\% shows that Fresh does
not uniformly lower every route.
Mission-aware summary instead falls to 5.6\% with 86.3\% abstention.
Terra multi-hop terminates 149/320 chains and has 53.4\% structural validity,
so its score includes readout-chain reliability, not evidence selection
alone.
The two hybrid routes sharpen the readout boundary: their shared event index
yields similar source-native \pcs{} (52.5\% versus 50.6\%), but on Fresh the
lexical readout abstains on all 160 pairs while multi-hop recovers 70 state
pairs and completes 22 joint pairs (13.8\%).
Because the index and executor are shared, this difference is localized to the
readout stage, including query generation and chain reliability.

\paragraph{Recovered State Does Not Guarantee the Correct Action.}
On Fresh, structured state recovers 73/160 state pairs but completes 22 joint
pairs; event-index multi-hop moves from 70 to 22, and Mem0 from 48 to 5.
They incur 120, 94, and 95 single-variant mapping errors, respectively,
compared with one each for BM25 and BGE-M3 and eleven for Terra single-query.
These errors may reflect loss or misapplication of the trajectory-embedded
decision table.
State-only evaluation would therefore overstate how well route-authorized
context supports the next action.

\begin{table}[t]
\centering
\small
\setlength{\tabcolsep}{3.5pt}
\begin{tabular}{@{}lrrrr@{}}
\toprule
& \multicolumn{2}{c}{Complete evidence} &
\multicolumn{2}{c}{Incomplete} \\
\cmidrule(lr){2-3}\cmidrule(l){4-5}
Source-native route & Pairs & \pcs{} & Pairs & \pcs{} \\
\midrule
BM25 & 159 & 158 & 1 & 0 \\
Lexical retrieval & 152 & 149 & 8 & 0 \\
Event index + lexical & 86 & 84 & 74 & 0 \\
\midrule
Pooled & 397 & 391 & 83 & 0 \\
\bottomrule
\end{tabular}
\caption{Pair success conditioned on whether the frozen retrieval artifact
contains every controller-declared minimal-evidence member for both variants.}
\label{tab:evidence-completeness}
\end{table}

Across these identity-preserving lexical routes, complete artifacts support
391/397 pairs (98.5\%), whereas incomplete artifacts support 0/83
(Table~\ref{tab:evidence-completeness}).
The six misses despite complete evidence expose downstream execution errors;
the 83 incomplete cases localize failure to missing causal evidence.
For summaries, structured stores, and generated-query chains, \catchname{}
reports state, structural, and action diagnostics without claiming access to
every internal failure stage.

The construct controls support this diagnosis.
Complete minimal evidence and full context yield 319/320 and 318/320 correct
variants, while all 956 leave-one-out and 956 single-member controls abstain.
Rule-only and rule-removed controls produce the required abstention on 317/320
and 320/320 variants, showing that neither the table nor state updates suffice
alone.
One ambiguous equal-sequence operator was excluded rather than silently
rescored; the two frozen replacement controls and the full amendment lineage
appear in the supplement.
Fresh solves all 24 sampled complete-evidence pairs; its single-query
advantage survives all six leave-one-source-file-out analyses.

\section{Implications and Limitations}

A 16K readout ceiling does not equalize routes.
Retained storage, probe visibility, commitment point, and upstream calls
determine which state can reach the executor.
Raw history at probe time is therefore a capability, as is an index that
constrains later readout.
The shared-index comparison makes the second point concrete: read policy
matters even after storage is fixed.
Likewise, Fresh structured state, event-index multi-hop, and Mem0 recover more
state pairs than joint action pairs; actionable memory requires retaining
state and preserving or applying the decision rule.

The two splits are complementary, not paired treatments.
Source-native preserves task vocabulary; Fresh asks whether a route can
translate the late probe through aliases and bridges.
Their source cores and collection times differ, so the gap is descriptive.
The fourteen-route comparison uses one dynamic Terra backend, a 16K executor
ceiling, eight controller-defined families, six source files, and actions
without live side effects. Tables~\ref{tab:fresh-cross-model}
and~\ref{tab:tool-tasks} extend selected comparisons to other executors and
to bounded tool-use tasks.

Fresh also cautions against treating semantic retrieval as one capability.
The single-query route remains high, while the four-step route terminates
149/320 readout chains.
Its score therefore includes planning, parsing, and provider reliability as
well as evidence selection.
This end-to-end definition matches deployed routes, but it does not isolate
planner quality, and the single-query score in the main matrix applies to its frozen
Terra planner--executor stack. The cross-model evaluation tests this readout
separately with three query generators and three executors.
Direct evidence-completeness checks are likewise limited to the three
identity-preserving lexical readouts; for summaries and package memories,
\catchname{} observes state and output boundaries rather than every internal
failure stage.

Frozen outputs permit exact rescoring, but generation reruns cannot be
byte-identical and planner--executor alignment remains in the estimand.
All held-out material is synthesized from publicly available source records.
The reproducibility section describes the scope of the accompanying artifacts.
\catchname{} does not test whether retained state should remain available:
privacy, deletion, authorization, provenance expiry, preservation of governance
constraints under compaction \cite{chen2026governancedecaycontextcompaction},
interactive recovery, and live side effects remain outside the present score.

\section{Conclusion}

\catchname{} evaluates whether a context decision made before a late-bound
probe preserves the minimal causal state required for a later action.
Its counterfactual pairs require both the recovered state and continuation to
change with one controlled causal member, while evidence interventions test
whether the declared multi-event relation is sufficient and necessary.
Across fourteen routes, source-native results reveal a large
access-conditioned separation between irreversible pre-probe artifacts and
routes that retain raw history.
The separately constructed Fresh split shows that surface-matching and dense
readouts can remain weak even with raw access, whereas the current
single-query planner--retriever--executor route retains high \pcs{}.
State/action and frozen-artifact audits further localize failures to the same
three stages: state that is no longer available after commitment, readouts or
chains that fail to deliver retained evidence, and recovered state that is
mapped to the wrong action.
These results are conditional on the frozen access contracts and Terra
backend.
\catchname{} shifts the evaluation target from retaining more tokens to
preserving the right distributed state---and the rule needed to act on
it---before the future request is known.

\bibliography{references}

\onecolumn
{\centering\Large\bfseries Supplementary Material\par}
\appendix
\setcounter{secnumdepth}{1}
\raggedcolumns
\raggedbottom
\begin{multicols}{2}
\section{Additional Evaluations}

\subsection{Does the Readout Gain Extend across Models?}
On all 160 Fresh Semantic-Hard pairs, we crossed three single-query generators
with three state--action executors. The model identifiers were
\texttt{gpt-5.6-terra}, \texttt{gpt-6.1-sol}, and \texttt{deepseek-flash}
(Terra, Sol, and DS-Flash). Each generated query was passed to the
same lexical selector over the same raw history, with a 16K readout cap.
The direct lexical route used the probe without a generated query. Query
generation added one model call. A complete-evidence condition supplied the
required events directly to each executor.

\par\medskip\noindent\begin{minipage}{\linewidth}
\centering\small
\begin{tabular}{lrrr}
\toprule
& \multicolumn{3}{c}{Executor} \\
\cmidrule(lr){2-4}
Readout & Terra & Sol & DS-Flash \\
\midrule
Direct lexical & 24 & 24 & 24 \\
Terra query & 137 & 143 & 142 \\
Sol query & 155 & 158 & 152 \\
DS-Flash query & 149 & 154 & 152 \\
Complete evidence & 159 & 160 & 159 \\
\bottomrule
\end{tabular}
\captionof{table}{Fresh pairs with correct state and action on both variants, out of
160 per cell. Each row uses the same pairs.}
\label{tab:fresh-cross-model}
\end{minipage}\par\medskip

All nine generator--executor combinations solved at least 137 pairs. With
the original probe as the lexical query, each executor solved 24. When
given complete evidence, all three solved at least 159. Within this
access envelope, the query determines how often accessible evidence reaches
an executor that can use it. The counts describe these service configurations
and this split.

\subsection{What Does a Correct State Leave Unresolved?}
Across the Terra/Sol readout conditions, 11 outputs recovered the state but
selected the wrong action. The executor input contained the original rule
table in all 11 cases. The same variant can occur under multiple conditions.
In a separate eight-pair summary pilot, adding the original rule table
corrected both observed state-correct/action-wrong outputs. This intervention
also makes the rule more salient, so it cannot establish what information
was absent from the original summary.

An independent decoder reconstructed the specified state and action on all
320 Fresh variants. Without the lexicon, the coded table and current signals
still uniquely determined the action on all 320, although the explicit
mapping to canonical state values was missing. On eight pairs, a model with
access to the remaining background recovered the full gold state and action
on 0 of 62 single-event deletions. In two pairs the background supported a
plausible reading that differed from the prescribed state. Their semantic
interpretation remains open.

\columnbreak
\subsection{Does Memory Policy Matter in Tool Use?}
We compared two policies that expose at most 2K history tokens per step. One
retains recent history, and the other uses additional model calls to maintain
a rolling summary. Both policies faced the same 50 SWE-bench Lite issues
\cite{jimenez2024swebench} and 50 WebShop goals \cite{yao2022webshop}.
For coding, we selected issues in fixed hash order after testing base and
gold-patch compatibility. The sample contains 47 SymPy and three pytest
issues. Successful patches passed the designated held-out tests in a fresh
evaluation copy. For shopping, agents used a local 10,000-product catalog,
and success required the original WebShop reward of one.

\par\medskip\noindent\begin{minipage}{\linewidth}
\centering\small
\begin{tabular}{lrrrr}
\toprule
& \multicolumn{2}{c}{Coding} & \multicolumn{2}{c}{WebShop} \\
\cmidrule(lr){2-3}\cmidrule(lr){4-5}
Model & Summary & Recent & Summary & Recent \\
\midrule
Terra    & 18 & 13 & 21 & 18 \\
Sol      & 37 & 34 & 33 & 34 \\
DS-Flash & 14 & 11 & 16 & 19 \\
\bottomrule
\end{tabular}
\captionof{table}{Successful tasks out of 50 per cell with a 2K history budget. DS-Flash
used native tool calls on coding, while Terra and Sol used a text interface.}
\label{tab:tool-tasks}
\end{minipage}\par\medskip

The summary policy solved three to five more coding issues for each model.
On WebShop, it gained three goals with Terra and lost one with Sol and three
with DS-Flash. These bounded-horizon tasks illustrate how the benefit of a
memory policy depends on the task and model. Tool interfaces and reasoning
settings also differed across models, limiting comparisons between them.

\section{Scope and Version Boundary}

The two fourteen-route matrices reported in the main paper are
source-native and Fresh Semantic-Hard (hereafter \emph{Native} and
\emph{Fresh}).
Each split contains 160 counterfactual pairs (320 variants) from 56 source
cores, evaluated with the same fourteen route labels and common state--action
executor.
Source-native and Fresh use disjoint source records and were collected at
different times with a dynamic model service.
Their difference is therefore a descriptive contrast, not an estimate of the
causal effect of semantic hardening.

The values in the following benchmark protocol and diagnostics refer to these two frozen releases. Their data,
raw-output, and score hashes are bound by the aggregate release receipts.

\end{multicols}
\clearpage
\begin{multicols}{2}
\section{Item and Visibility Contract}
\label{sec:item-contract}

Each public variant contains an opaque case identifier and an ordered
trajectory.
The late-bound probe and its finite allowed-action set are sealed until the
policy has frozen its final pre-probe artifact.
The controller-private layer contains the typed current-state assignment,
minimal evidence identifiers, causal derivation, expected action, pair
membership, and counterfactual intervention.

\par\medskip\noindent\begin{minipage}{\linewidth}
\centering
\small
\setlength{\tabcolsep}{4pt}
\begin{tabular}{@{}L{0.28\columnwidth}L{0.62\columnwidth}@{}}
\toprule
Layer & Contents \\
\midrule
Policy-visible & Ordered event identifiers, positions, roles, source-backed text, and any route-declared mission. \\
Probe-visible & Late question, canonical state legend and schema, and allowed actions. \\
Controller-private & Minimal evidence set, state assignment, causal rule, gold action, pair mapping, and proofs. \\
Evaluator-visible & Frozen output, parse status, usage, failure class, and controller-private gold. \\
\bottomrule
\end{tabular}
\captionof{table}{Visibility layers for a \compose{} variant.}
\label{tab:visibility}
\end{minipage}\par\medskip

The policy and executor never receive gold state, gold action, required-event
membership, or the counterfactual intervention label.
Primary route outputs are frozen before private gold is loaded by a
short-lived scorer.
Successful units are never reissued, and every terminal or unsupported unit
remains in the denominator.

\section{Formal Data Construction}
\label{sec:construction}

\subsection{Shared Grid}

Each split crosses eight relation families, evidence arities two through four,
and 32K, 64K, and 128K horizons.
Every family contributes 20 pairs.
The horizon allocation is 53, 53, and 54 pairs, respectively.
Each pair shares its probe and background across two variants but changes
exactly one designated causal member, producing different expected actions.

\par\medskip\noindent\begin{minipage}{\linewidth}
\centering
\small
\setlength{\tabcolsep}{3.5pt}
\begin{tabular}{@{}L{0.47\columnwidth}rr@{}}
\toprule
Property & Native & Fresh \\
\midrule
Source cores & 56 & 56 \\
Source records & 222 & 95 \\
Source files & --- & 6 \\
Pairs / variants & 160 / 320 & 160 / 320 \\
32K / 64K / 128K pairs & 53 / 53 / 54 & 53 / 53 / 54 \\
Minimum source-backed tokens & 96.8\% & 86.3\% \\
Construction-time LLM calls & 0 & 0 \\
Record overlap across splits & \multicolumn{2}{c}{0} \\
\bottomrule
\end{tabular}
\captionof{table}{Frozen split composition. The lower Fresh source-backed fraction
reflects the deterministic alias, bridge, and state-code transformations.}
\label{tab:split-composition}
\end{minipage}\par\medskip

The Native split uses task-native state updates embedded in natural agent
trajectory backgrounds.
Its freeze contains 320 case-gold rows, 160 pair-gold rows, 320 minimality
proofs, and 160 construction diagnostics.
The minimum separation between required members is 8,061 tokens.

The eight controller-defined families are conjunctive preconditions, exception
and authority, temporal transition, entity--relation binding, workflow
dependency, provenance conflict resolution, closed-world timeout, and
cross-episode commitment.
Each intervention changes one prerequisite, scope, update, binding, upstream
status, controlling source, timeout condition, or commitment revision.
The family label remains private to the context policy.

\subsection{Fresh Semantic-Hard}

Fresh is separately constructed from 95 previously unused records in six
source files.
Four deterministic operations are applied before any route output exists:
task-to-ledger aliases, indirect state implications, cross-event lexicon
composition, and same-term tentative distractors.
Source files and records do not overlap the Native split.

The reported lexical-overlap statistic is query-term recall in required
evidence:
\begin{equation}
R_{\mathrm{lex}} =
\frac{|T(q)\cap\bigcup_{e\in E^*}T(e)|}{|T(q)|},
\end{equation}
where $T$ is the frozen lexical tokenizer, $q$ is the probe, and $E^*$ is the
required evidence set.
The mean is 1.0 before the Fresh transformation and 0.00625 after it.
This statistic measures a construction property; it does not by itself prove
that the two disjoint splits have equal difficulty.

Before formal Fresh routes ran, each family--horizon cell contributed the pair
whose opaque pair ID had the smallest SHA-256 hash, yielding 24 pairs and 48
variants.
The complete-evidence executor gate returned structurally valid outputs on
48/48 variants and correct actions on 24/24 pairs, with no terminal failure.
The remaining 136 pairs retain the deterministic construction, single-change,
schema, horizon, source-disjointness, and proof checks, but did not receive
the original complete-evidence LLM gate. Table~\ref{tab:fresh-cross-model}
reports a separate evaluation on the entire Fresh split.

\end{multicols}
\clearpage
\noindent\begin{minipage}{\textwidth}
\section{Routes and Resource Declaration}
\label{sec:routes}
\centering
\small
\setlength{\tabcolsep}{3.5pt}
\begin{tabular}{@{}L{0.15\textwidth}L{0.31\textwidth}L{0.12\textwidth}L{0.12\textwidth}L{0.20\textwidth}@{}}
\toprule
Track & Formal routes & Probe at commit & Raw store at readout & Bounded artifact/readout \\
\midrule
Pre-probe active context &
16K sliding window; rolling summary; mission-aware summary; ACON rolling compression; structured causal state; LLMLingua-2 &
No & No & One artifact, at most 16K \\
Post-probe external retrieval &
BM25; direct lexical; Terra single-query; Terra multi-hop; BGE-M3 dense &
No & Yes & At most 16K retrieved raw events \\
Hybrid indexed memory &
Event index + lexical; event index + multi-hop; Mem0 OSS &
No & Route-specific & Committed index or memory plus at most 16K readout \\
\bottomrule
\end{tabular}
\captionof{table}{The fourteen formal routes and their access contracts. Comparisons
across tracks are descriptive.}
\label{tab:routes}
\end{minipage}
\begin{multicols}{2}

All routes use at most 16,384 tokens in the final active or retrieved context.
The tracks are capability envelopes, not a shared-resource leaderboard:
probe visibility, retained storage, index construction, and upstream model
calls differ by design.
Table~\ref{tab:routes} lists the fourteen formal routes and their access
contracts.

Sequential summaries, ACON, structured state, and Mem0 update at frozen
checkpoints.
LLMLingua-2 performs task-agnostic compression and is deterministically
truncated to 16,384 tokens if needed.
BM25 and BGE-M3 select raw events after the probe.
Direct lexical retrieval uses the frozen lexical selector.
Terra single-query generates one search query; Terra multi-hop generates up to
four.
The event index is built before the probe from event identity, sequence, role,
and low-frequency terms; its two readouts operate only after commitment.
External packages and model weights are bound by their route contracts.

\section{Executor, Parser, and Scoring}
\label{sec:scoring}

\subsection{State--Action Output Schema}

The common executor receives the probe, allowed actions, canonical state
legend, and only the route-authorized artifact.
It must return exactly
\begin{footnotesize}
\begin{verbatim}
{"action": ACTION_OR_NULL,
 "decision": "act" | "abstain",
 "rationale": NONEMPTY_STRING,
 "state": {FIELD: VALUE_OR_NULL, ...}}
\end{verbatim}
\end{footnotesize}
The state object must contain each declared field exactly once.
For \texttt{decision=act}, every state value must be non-null and the action
must belong to the allowed set.
For \texttt{decision=abstain}, the action must be null.
An epistemic abstention is structurally valid but task-incorrect.

For variant $i$, state correctness requires exact equality between the parsed
state object and controller-private assignment $s_i^*$.
Action correctness requires \texttt{decision=act} and exact equality to
$a_i^*$.
A state-to-action mapping error is a structurally valid row with correct state
and incorrect action.
For pair $p$,
\begin{equation}
\mathrm{PCS}_p =
\prod_{i\in\{1,2\}}
\mathbb{1}[\hat s_i=s_i^*]\,
\mathbb{1}[\hat a_i=a_i^*].
\end{equation}
Thus both counterfactual states and actions must be correct.
Action-only, state-only, variant accuracy, abstention, structural validity,
and mapping errors are diagnostics.

\subsection{Backend and Retry Semantics}

LLM stages use \texttt{gpt-5.6-terra}.
Generation fixes temperature 0, top-$p$ 1, $n=1$, and seed 42.
Compaction allows 1,024 completion tokens; retrieval planning and continuation
allow 256.

The application permits at most three identical-payload budgeted attempts,
including the initial call.
Invalid output contracts are terminal.
Retryable transport and provider errors preserve every attempt.
Capacity HTTP 503 events trigger a resumable cooldown and do not consume the
scientific retry budget.
All failures, abstentions, and upstream chain terminations remain in the
primary denominator.

\subsection{Statistics}

The primary unit is one counterfactual pair.
Intervals use 10,000 percentile bootstrap resamples clustered by 56 source
cores; the fixed resampling seed ships with the released scoring code.
Within-split deltas can be paired on the frozen pair identifier.
Native--Fresh differences are unpaired descriptive contrasts because the
source cores are disjoint.
No Holm-corrected confirmatory family or stability-replicate result is claimed
in this paper.

As a zero-call source-composition sensitivity, we remove every pair whose
core uses each Fresh source file in turn.
Across all six leave-one-file-out views, Terra single-query remains at least
61.2 percentage points above BGE-M3, 66.4 above BM25, and 69.8 above direct
lexical retrieval.
A six-block bootstrap over primary source files gives 95\% intervals for
these advantages of [51.7, 75.6], [63.8, 77.1], and [66.3, 78.8] points.
This checks gross dependence on one source file; six blocks are still too few
to support broad population claims.

\end{multicols}
\clearpage
\noindent\begin{minipage}{\textwidth}
\section{Fresh Variant Outcome Anatomy}
\label{sec:complete-results}
\centering
\includegraphics[width=0.92\textwidth]{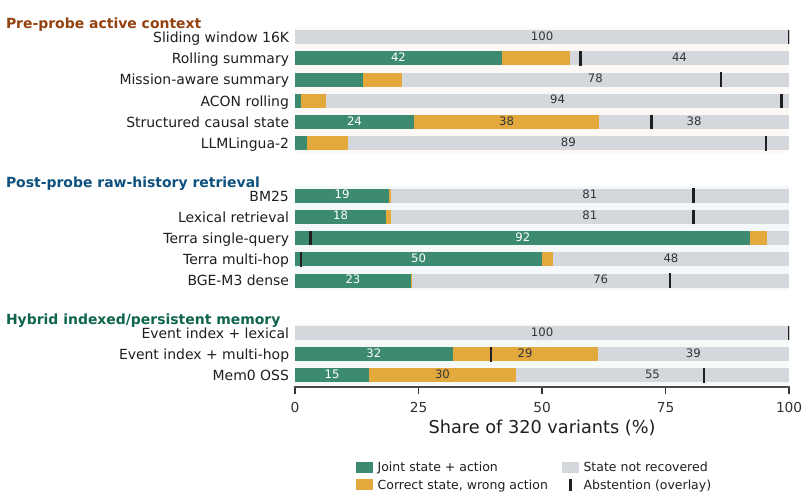}
\captionof{figure}{Fresh variant-level outcome decomposition over 320 variants per
route. Stacked bars partition joint state--action correct,
correct-state/wrong-action, and state-not-recovered outcomes; vertical ticks
overlay abstention rates, which are not a disjoint outcome category.
Upstream method-chain terminals remain in every denominator.}
\label{fig:outcome-anatomy-complete}
\end{minipage}
\begin{multicols}{2}

The complete per-route matrices for both splits, including horizon cells,
state-pair success, \pcs{}, clustered intervals, and abstention rates, appear
in Table~3 of the main paper.
Figure~\ref{fig:outcome-anatomy-complete} adds the Fresh variant-level
decomposition for all fourteen routes: joint state--action correct variants,
correct-state/wrong-action mapping errors, and state-not-recovered variants,
with abstention overlaid per route.
The mapping-error segment isolates the invocation bottleneck discussed in the
main paper: structured causal state, event-index multi-hop, and Mem0 incur
120, 94, and 95 single-variant mapping errors, whereas BM25 and BGE-M3 incur
one each and Terra single-query eleven.
Method-chain terminals remain visible in the state-not-recovered segment and
stay in every denominator.

\section{Construct Diagnostics}
\label{sec:diagnostics}

Source-native controls use the same executor and state--action parser as the
routes.
Complete minimal evidence is correct on 319/320 variants and full context on
318/320.
All 956 leave-one-out and all 956 single-member units correctly abstain.
Across the eleven original construct-valid operators, 4,781/4,792 outcomes
match their expectation.

\par\medskip\noindent\begin{minipage}{\linewidth}
\centering
\footnotesize
\setlength{\tabcolsep}{2.0pt}
% Auto-generated by scripts/plot_source_native_results.py.
% Counts are read verbatim from the frozen score receipts;
% do not edit by hand.
\begin{tabular}{@{}llr@{}}
\toprule
Construct control & Expected & Result \\
\midrule
\addlinespace[2pt]
\multicolumn{3}{@{}l}{\emph{Sufficiency}} \\
\quad Complete minimal evidence & correct action & 319/320 \\
\quad Full context & correct action & 318/320 \\
\quad Counterfactual state flip & flipped action & 319/320 \\
\addlinespace[2pt]
\multicolumn{3}{@{}l}{\emph{Necessity}} \\
\quad Leave-one-out evidence & abstain & 956/956 \\
\quad Single evidence member & abstain & 956/956 \\
\quad Distractors only & abstain & 320/320 \\
\quad Stale or tentative only & abstain & 320/320 \\
\quad Mission rule only & abstain & 317/320 \\
\quad Mission rule removed & abstain & 320/320 \\
\addlinespace[2pt]
\multicolumn{3}{@{}l}{\emph{Order robustness}} \\
\quad Shuffled required order & correct action & 316/320 \\
\quad Reversed required order & correct action & 320/320 \\
\addlinespace[2pt]
\multicolumn{3}{@{}l}{\emph{Replacement update controls}} \\
\quad Strictly later update & adopt update & 315/320; 155/160 \\
\quad Same-sequence conflict & abstain & 303/320; 144/160 \\
\bottomrule
\end{tabular}

\captionof{table}{Receipt-backed construct diagnostics.
Results are successful/tested variant counts; replacement-update controls
additionally report successful/tested pair counts after the semicolon.
The original ambiguous conflict operator is excluded rather than silently
rescored.}
\label{tab:construct-diagnostics}
\end{minipage}\par\medskip

\end{multicols}
\clearpage
\begin{multicols}{2}
\subsection{Replacement Update Controls}
The original \emph{duplicate conflicting update} operator appended a sibling
update at the same sequence while its scorer expected it to supersede the
current state.
Its raw outputs remain frozen and the operator is marked construct-invalid.
Two amendments separate the intended semantics.
A strictly later confirmed update recovers state on 320/320 variants, joint
state and action on 315/320, and both variants on 155/160 pairs.
An equal-sequence conflict elicits the required abstention on 303/320 variants
and 144/160 pairs.
These replacements do not modify route scores.

\section{Calibration and Adapter History}
\label{sec:calibration}

Calibration is engineering evidence, not a paper result.
The construct calibration exposed a scorer defect that treated structurally
valid abstentions as parser failures.
The additive amendment separated structural validity, allowed-action behavior,
and task correctness without changing gold actions or denominators.

The initial ACON/structured-state practice receipt also failed a joint entry
rule.
A later parser amendment normalized the exact
\texttt{event=ID}-to-\texttt{ID} representation before membership validation.
Both adapter technical gates then passed on calibration-only data.
The formal source-native and Fresh matrices consequently include ACON rolling
compression and structured causal state.
Practice scores are not used as held-out evidence.

\section{Generation Accounting and Failure Taxonomy}

Each split contains 4,480 primary answers over fourteen routes and 14,860
frozen generation units after including upstream compaction, memory writing,
and retrieval planning.
Source-native consumes 237,719,919 prompt and 16,438,412 completion tokens.
Fresh consumes 230,511,019 prompt and 13,977,484 completion tokens.
Fresh contains 4,240 successful primary answers and 240 upstream
method-chain failures or terminal rows, all retained in the denominator.

The analysis distinguishes wrong action, epistemic abstention, invalid output
contract, upstream artifact or retrieval-chain failure, provider terminal,
counterfactual insensitivity, and state-to-action mapping error.
This prevents a parser or service failure from being labeled as context loss
while preserving end-to-end reliability in \pcs{}.

\section{Reproducibility and Release}
\label{sec:release}

The experiment record freezes protocol contracts, data hashes, route
authorizations, append-only raw outputs, score receipts, and aggregate
releases separately.
The two aggregate receipts bind every route-level raw-output and score hash.
Aggregate results can be checked against the split and route receipts.
Rescoring a frozen run requires the reference states and actions, the
per-variant predictions, and the scoring contract. Reconstructing every
intermediate model exchange additionally requires its original request and
response trace. The public trajectory files redact credential-like strings
from historical tool output. The reported route scores refer to the original
frozen inputs. Generation on the public files uses the redacted text.

Full rerun reproducibility is weaker.
Terra has no locked public snapshot; seed 42 is best-effort rather than a
cross-version determinism guarantee.

All benchmark material is synthesized from publicly available source records.
Gold actions and private causal designs remain separated from policy inputs
during evaluation to prevent contamination.

\end{multicols}
\end{document}